\documentclass[acmsmall,screen]{acmart}

\AtBeginDocument{%
  }

\usepackage{multirow}
\usepackage{subcaption}
\usepackage{tcolorbox}
\usepackage{enumitem}
\setlist[itemize]{leftmargin=*}

\newcommand{\tool}{\textsc{DiffScenario}}

\begin{document}

\title{Interaction-Aware Diffusion for Safety-Critical Scenario Generation via Latent World Models}

\author{Huiwen Yang}
\orcid{0009-0008-5420-7388}
\affiliation{%
  \institution{Nanjing University of Aeronautics and Astronautics}
  \city{Nanjing}
  \country{China}}
\email{yhw\_yagol@nuaa.edu.cn}

\author{Yu Zhou}
\orcid{0000-0002-3723-7584}
\authornote{Corresponding authors.}
\affiliation{%
  \institution{Nanjing University of Aeronautics and Astronautics}
  \city{Nanjing}
  \country{China}}
\email{zhouyu@nuaa.edu.cn}

\author{Luciano Baresi}
\orcid{0000-0001-6467-837X}
\affiliation{%
  \institution{Politecnico di Milano}
  \city{Milan}
  \country{Italy}}
\email{luciano.baresi@polimi.it}

\author{Taolue Chen}
\orcid{0000-0002-5993-1665}
\authornotemark[1]
\affiliation{%
  \institution{Birkbeck, University of London}
  \city{London}
  \country{United Kingdom}}
\email{t.chen@bbk.ac.uk}

\renewcommand{\shortauthors}{Yang et al.}

\begin{abstract}
Effective simulation-based testing of autonomous driving systems (ADSs) requires realistic and safety-critical scenarios in which surrounding vehicles interact with the ego vehicle to expose unsafe decisions. However, search-based methods rely on costly simulation runs to observe such interactions, whereas learning-based methods are either constrained by predefined behavior templates or primarily guided by adversarial objectives that overlook the resulting interactions. In this paper, we present DiffScenario, an interaction-aware scenario generation framework that combines a conditional diffusion model with a latent world model. The world model predicts how the ego vehicle responds to candidate trajectories of surrounding vehicles and evaluates the scenario risk and interaction intensity, which are used to fine-tune the diffusion model to generate safety-critical scenarios. Furthermore, smoothness guidance during sampling ensures that the generated trajectories can be tracked by simulator controllers. We evaluate DiffScenario against four baselines on two ADSs: one end-to-end and one modular. The results show that, after filtering out false-positive collisions, DiffScenario achieves the highest valid collision rates of 21.00\% and 18.50\% on the two ADSs, outperforming the strongest baseline by 31.25\% and 23.33\%, respectively, while maintaining the realism and executability of the generated trajectories.
\end{abstract}



\maketitle

\section{Introduction}
\label{sec:intro}

Autonomous driving systems (ADSs) promise to revolutionize road transportation by shifting perception, prediction, planning, and control from human drivers to software~\cite{zhao2024autonomous}. However, serious crashes involving autonomous vehicles~\cite{ntsb2019tempe,nhtsa2024cruise} and more than 1,400 ADS-related collisions reported in California as of May 2026~\cite{2026dmvcrashreport} highlight the need for comprehensive testing and evaluation before deployment.

Simulation-based testing evaluates an ADS in controllable virtual environments before deployment~\cite{tang2023survey}, and its effectiveness depends on the input test cases, i.e., scenarios~\cite{sctrans2024}. Within a scenario, the ADS under test controls the \emph{ego vehicle}, while the scenario generator controls the surrounding vehicles, referred to as \emph{NPCs}, in the simulated environment. Effective testing relies on the \emph{interactions} between NPCs and the ego vehicle, in which NPC maneuvers such as cut-ins force the ego vehicle to respond by braking or steering. Scenarios lacking such interactions rarely challenge an ADS in complex traffic, whereas overly aggressive NPC maneuvers often leave the ego vehicle insufficient time to react, resulting in unavoidable crashes. Therefore, generating realistic scenarios with safety-critical interactions is essential for effective ADS testing~\cite{ding2023survey}.

Existing scenario generation methods can be broadly categorized into search-based and learning-based approaches. Although effective at exposing ADS violations, these approaches face challenges in efficiently generating realistic, diverse, and safety-critical interactions between NPCs and the ego vehicle.

\begin{itemize}
   \item \emph{Search-based} methods explore scenario parameters, such as the initial states and maneuvers of NPCs, through evolutionary algorithms or fuzzing~\cite{li2020avfuzzer,drivefuzz2022,huai2023scenorita,cheng2023behavexplor,lin2024tmfuzzer,chen2026c2cfuzz}. These methods typically require repeated execution of candidate scenarios with the ADS in a high-fidelity simulator to observe the resulting interactions and assess scenario risk, making exploration of the large search space costly. Although surrogate models can reduce the number of simulation runs~\cite{haq2022samota,wang2024dance,yang2026simadfuzz,liang2026ptop}, they typically predict scenario risk from previous simulation outcomes rather than explicitly modeling the ego vehicle's response to NPC behaviors. Furthermore, many search-based methods restrict NPC behaviors to scripted or rule-based maneuvers~\cite{lin2024tmfuzzer,drivefuzz2022,wang2024dance}, potentially compromising scenario realism and behavioral diversity.

    \item \emph{Learning-based} methods leverage domain knowledge or driving data to generate more realistic scenarios~\cite{ding2023survey,song2026genai}. Some approaches employ large language models (LLMs) to generate scenarios from textual descriptions, accident reports, or traffic rules~\cite{zhang2024chatscene,tang2024legend,deng2025target}. However, they rely on predefined templates, which restricts maneuver diversity. Other approaches move beyond template-based generation by directly optimizing adversarial driving trajectories using learned traffic priors~\cite{rempe2022strive}, but still struggle to capture multimodal multi-vehicle behaviors.
\end{itemize}

Among learning-based approaches, diffusion models offer a promising means of improving the realism and diversity of generated scenarios~\cite{jiang2023motiondiffuser,zhong2023ctg}. By learning from driving logs, they can generate realistic and diverse driving trajectories of NPCs without relying on predefined behavior templates. However, generating realistic trajectories alone does not necessarily yield safety-critical scenarios, particularly given the rarity of such scenarios in driving logs. To address this issue, existing diffusion-based methods guide reverse sampling with adversarial objectives~\cite{xu2025diffscene,xie2024advdiffuser,chang2024safesim}. These adversarial objectives, however, primarily characterize scenario risk through vehicle proximity rather than explicitly accounting for how the ego vehicle responds to the generated NPC trajectories. Consequently, the generated scenarios may lead to unavoidable collisions rather than expose unsafe decisions of the ADS. Moreover, adversarial guidance during sampling can produce abrupt maneuvers that are difficult for simulator controllers to track accurately~\cite{dauner2023parting}.

To address these limitations, we present {\tool}, an interaction-aware scenario generation framework that combines a conditional diffusion model with a latent world model. {\tool} first trains the world model on driving logs to roll out how the ego vehicle responds to candidate NPC trajectories. Using the predicted ego trajectory, the world model estimates both the scenario risk, which reflects whether the situation remains dangerous after the response, and the interaction intensity, which measures how much the NPC maneuvers force the ego trajectory to change. Then, {\tool} fine-tunes a diffusion model pretrained on driving logs with these two feedback signals from the world model, guiding it to generate realistic NPC trajectories that trigger safety-critical interactions. Finally, {\tool} samples NPC trajectories with smoothness guidance to keep them trackable by simulator controllers, so that the intended interactions occur during simulation.

We implement {\tool}, train it on the nuPlan dataset~\cite{karnchanachari2024nuplan}, and evaluate its effectiveness in CARLA~\cite{dosovitskiy2017carla} on two ADSs, the end-to-end InterFuser~\cite{shao2023safety} and the modular Autoware~\cite{autoware2026}, against two search-based and two learning-based baselines. After filtering out false-positive collisions (e.g., NPCs crashing into the rear of the ego vehicle), {\tool} achieves the highest valid collision rates of 21.00\% on InterFuser and 18.50\% on Autoware, outperforming all baselines on both systems. In the ablation study, fine-tuning with the risk and interaction feedback of the world model raises the valid collision rate, while smoothness guidance during sampling reduces the trajectory tracking error and keeps NPC trajectories close to natural driving.

\smallskip
\noindent\textbf{Contributions.} The contributions of this paper are summarized as follows.
\begin{itemize}
    \item We propose {\tool}, an interaction-aware scenario generation framework that pretrains a diffusion model on driving logs, fine-tunes it with feedback from a latent world model, and applies smoothness-guided sampling to ensure controller trackability during simulation testing.

    \item We design a latent world model that rolls out how the ego vehicle responds to candidate NPC trajectories and evaluates both the scenario risk and the interaction intensity to guide the diffusion model toward safety-critical interactions.

    \item We evaluate {\tool} against two search-based and two learning-based baselines on both an end-to-end ADS and a modular ADS, demonstrating that it triggers more valid collisions with a low false-positive rate while preserving realism.
\end{itemize}

\section{Background}
\label{sec:background}

\subsection{Simulation Scenarios for ADS Testing}

A simulation scenario describes the temporal evolution of a driving environment as an ordered sequence of scenes, each of which is a snapshot of the simulated world at one timestamp~\cite{ulbrich2015defining}. A scene contains the road layout, the traffic light states, and the traffic participants, including the ego vehicle and the surrounding NPCs. We describe the state of each vehicle by its position, speed, and heading, i.e., $(x,y,v,\psi)$. Combined with the road geometry, the evolution of these states over consecutive scenes reveals the maneuvers of a vehicle, such as accelerating, braking, and changing lanes.

\begin{figure}[htbp]
    \centering
    \includegraphics[width=0.7\linewidth]{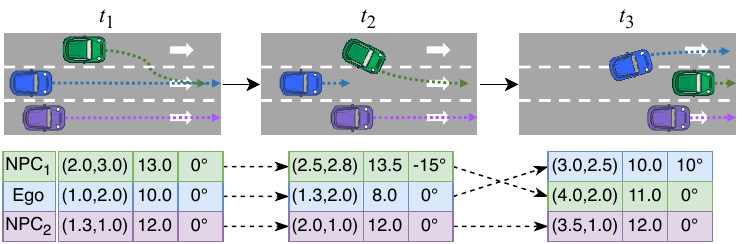}
    \Description{Example of a Simulation Scenario}
    \caption{Example of a Simulation Scenario}
    \label{fig:background}
\end{figure}

Figure~\ref{fig:background} illustrates a scenario across three scenes at $t_1$, $t_2$, and $t_3$. The green NPC$_1$ cuts from the upper lane into the lane of the blue ego vehicle. In response, the ego vehicle first brakes, as its speed drops from $10.0$ to $8.0$ at $t_2$, and then steers toward the upper lane, as its heading changes to $10^\circ$ at $t_3$. The purple NPC$_2$, in contrast, drives alongside the ego vehicle in the lower lane throughout the scenario without affecting its motion.

Formally, let $e$ denote the ego vehicle and $A$ denote the set of $K$ nearby NPCs at a reference timestamp $t_0$. The trajectory of each vehicle is split at $t_0$ into a historical trajectory $X^-$ of $T^-$ steps and a future trajectory $X^+$ of $T^+$ steps, where each step holds the state $(x,y,v,\psi)$. Let $(X_e^-,X_e^+)$ and $(X_A^-,X_A^+)$ denote the trajectories of $e$ and the NPCs in $A$, respectively. Then, the scene context available at $t_0$ is
\begin{equation}
    \mathcal{C}=(X_e^-,X_A^-,G,R_e),
    \label{eq:scene_context}
\end{equation}
where $G$ is the local road map with its traffic light states and $R_e$ is the route that the ego vehicle intends to follow.

As Figure~\ref{fig:background} shows, the interactions between the NPCs and the ego vehicle determine how challenging a scenario is. In simulation-based testing, the scenario generator specifies the NPC future trajectories $X_A^+$, while the ADS under test perceives the simulated world and controls the ego vehicle. A scenario is therefore effective at exposing unsafe decisions of the ADS when its NPCs interact with the ego vehicle and force the ADS to respond, as NPC$_1$ in Figure~\ref{fig:background} does. This response, however, is observed only after executing the scenario in the simulator, which is costly. World models offer an alternative, since they learn from driving logs to predict how the ego vehicle responds without running heavy simulations.

\subsection{Conditional Rollout with World Models}
\label{sec:bg_world_model}

A world model learns how an environment evolves and predicts its future states under given conditions~\cite{ding2025understanding}. In autonomous driving, world models have been used to support end-to-end driving~\cite{wang2024drivewm,zheng2025world4drive}, to train driving policies~\cite{li2024think2drive}, and to simulate the behaviors of traffic participants~\cite{zhang2023trafficbots}.

\begin{figure}[htbp]
    \centering
    \includegraphics[width=0.9\linewidth]{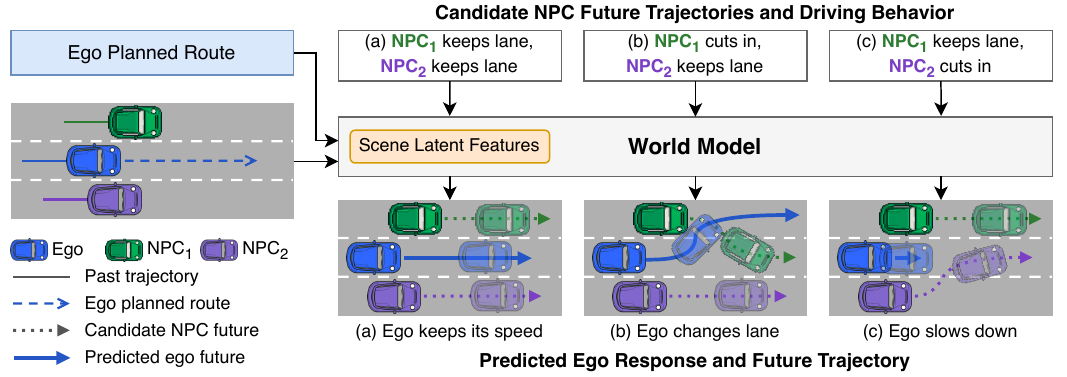}
    \Description{Ego Response Rollout Under Different NPC Trajectories}
    \caption{Ego Response Rollout Under Different NPC Trajectories}
    \label{fig:wm_rollout}
\end{figure}

Because the prediction is conditional, a world model can roll out the same scene history under different conditions and compare the resulting futures without querying a simulator. Figure~\ref{fig:wm_rollout} illustrates such conditional rollouts at the trajectory level, where the conditions are candidate future trajectories of the NPCs. The world model encodes the scene history and the map into scene latent features. Conditioned on the latent features, the planned route of the ego vehicle, and candidate NPC future trajectories, the model predicts the response of the ego vehicle as its future trajectory. In Figure~\ref{fig:wm_rollout}(a), the predicted blue ego vehicle keeps its speed when both NPCs keep their lanes. It changes into the upper lane when the green NPC$_1$ cuts in, as shown in Figure~\ref{fig:wm_rollout}(b), and slows down when the purple NPC$_2$ cuts in while NPC$_1$ occupies the upper lane, as shown in Figure~\ref{fig:wm_rollout}(c). The same scene history thus leads to distinct ego trajectories under different NPC behaviors.

The predicted response allows us to evaluate candidate NPC trajectories by their effect on the ego vehicle. Building on conditional behavior prediction~\cite{tolstaya2021identifying}, which identifies agent interactions from conditioned motion changes, we compare the ego response under candidate NPC trajectories with a counterfactual non-interactive response (e.g., (b) and (c) against (a) in Figure~\ref{fig:wm_rollout}) to measure the \emph{interaction intensity}, i.e., how far the NPCs force the ego vehicle away from the trajectory it would otherwise follow. Moreover, the predicted response indicates whether the ego vehicle can safely resolve the encounter, as the \emph{scenario risk} remains high if a close conflict persists even after the ego vehicle has responded.

\subsection{Diffusion Models for Trajectory Generation}
\label{sec:bg_diffusion}

Diffusion models~\cite{ho2020denoising} generate samples by iteratively denoising Gaussian noise, and have been applied in ADS testing to extend the operational design domains covered by simulation-based tests~\cite{baresi2025domain}. Since traffic can evolve in multiple ways (e.g., an NPC may keep its lane or change lanes), diffusion models can learn the joint motion of multiple vehicles from driving logs to generate diverse driving trajectories~\cite{jiang2023motiondiffuser}.

Formally, let $x_0=X_A^+$ denote the clean future trajectories of the NPCs and $c=(X_A^-,G,R_e)$ denote the generation context. During training, $x_0$ is perturbed at a random diffusion step $t$ into $x_t=\sqrt{\bar\alpha_t}\,x_0+\sqrt{1-\bar\alpha_t}\,\epsilon$, where $\epsilon\sim\mathcal N(\mathbf 0,\mathbf I)$ and the noise schedule $\bar\alpha_t$ decreases toward zero as $t$ grows. A denoising network $\epsilon_\theta(x_t,t,c)$ is trained to predict the injected noise $\epsilon$. During generation, the model starts from Gaussian noise and removes the predicted noise step by step. At any diffusion step $t$, inverting the perturbation with the predicted noise yields an estimate $\hat x_0=\bigl(x_t-\sqrt{1-\bar\alpha_t}\,\epsilon_\theta(x_t,t,c)\bigr)/\sqrt{\bar\alpha_t}$ of the clean trajectories. Because $\hat x_0$ is differentiable, an objective defined on clean trajectories can guide generation through its gradient, either by shifting intermediate samples during reverse sampling~\cite{zhong2023ctg} or by fine-tuning the denoiser parameters directly~\cite{clark2024draft}. Therefore, a diffusion model trained on driving logs can be guided toward properties such as safety-criticality and smoothness.

\subsection{Problem Formulation}
\label{sec:problem_formulation}

Based on the definitions and analysis above, we formulate scenario generation as the generation of NPC future trajectories conditioned on the scene context. Specifically, given the scene context $\mathcal C$ at $t_0$, the diffusion model samples the future trajectories $X_A^+$ of the NPCs, and the resulting scenario is then executed against the ADS under test in the simulator.

To make the generated scenarios effective for testing the ADS, we aim to generate NPC future trajectories that are \emph{realistic}, \emph{safety-critical}, and \emph{executable}.

\emph{Realism} requires the trajectories to resemble human driving behavior and conform to the road geometry, so that the exposed failures reflect real traffic. In {\tool}, a conditional diffusion model learns the distribution of NPC trajectories from real driving logs.

\emph{Safety-criticality} requires the NPCs to interact with the ego vehicle and create high-risk situations, so that unsafe decisions of the ADS can be exposed. In {\tool}, a world model predicts the ego response to candidate NPC trajectories and evaluates their scenario risk and interaction intensity to fine-tune the diffusion model.

\emph{Executability} requires the trajectories to be smooth enough for accurate execution in the simulator. Simulators do not replay generated trajectories directly, but track them with controllers (e.g., PID controllers), so local speed or steering jitter can cause tracking deviations. In {\tool}, smoothness guidance is applied during sampling to keep the generated trajectories trackable.

\section{Approach}
\label{sec:design}

\begin{figure}[htbp]
    \centering
    \includegraphics[width=0.95\linewidth]{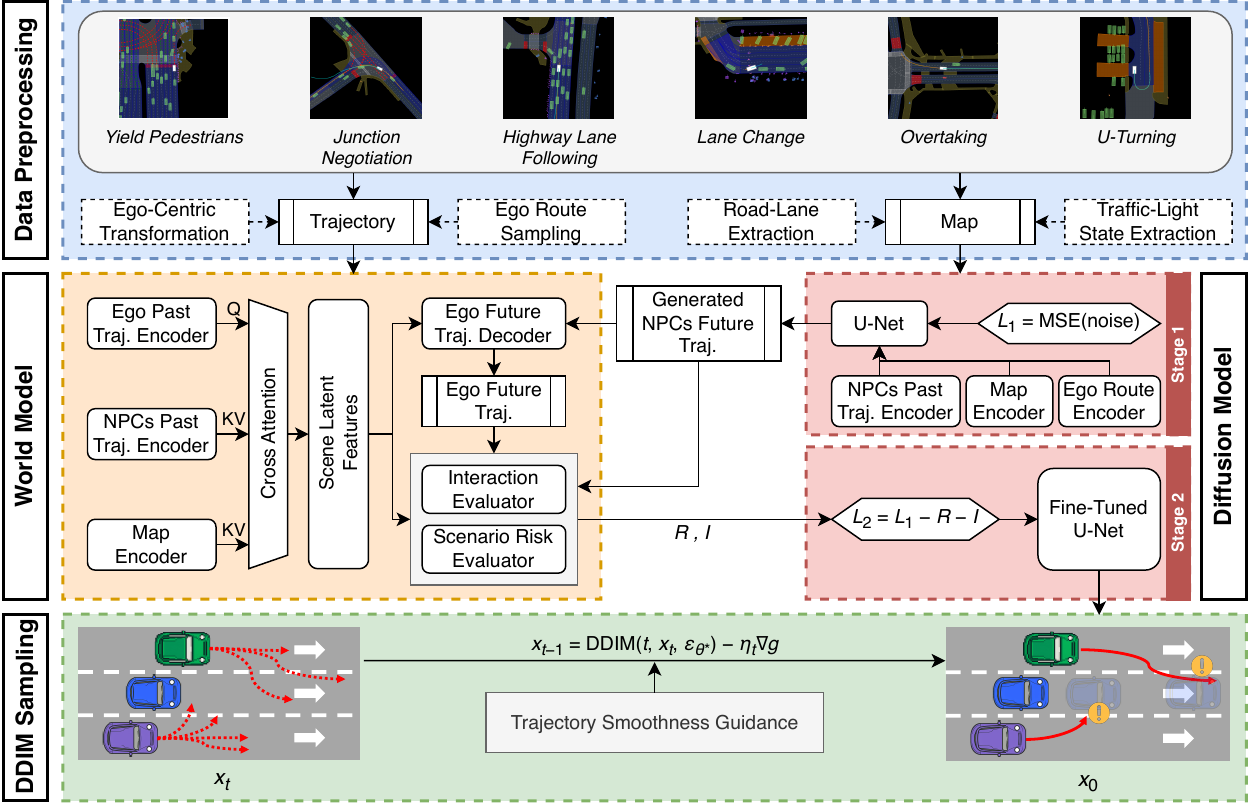}
    \Description{Overall Framework of DiffScenario}
    \caption{Overall Framework of {\tool}}
    \label{fig:framework}
\end{figure}

Figure~\ref{fig:framework} shows the framework of {\tool}, which combines a conditional diffusion model with a latent world model to generate realistic, safety-critical, and executable test scenarios. The framework consists of four components.

\begin{itemize}
    \item \textbf{Data Preprocessing} converts driving logs into ego-centric trajectory representations and extracts road and traffic light information from the map to train both models (Section~\ref{sec:data_preprocessing}).

    \item \textbf{World Model} encodes historical traffic and map context into scene latent features, rolls out the ego response to candidate NPC trajectories, and evaluates the resulting scenario risk and interaction intensity (Section~\ref{sec:world_model_training}).

    \item \textbf{Diffusion Model} generates NPC future trajectories in two stages. Stage~1 pretrains a conditional denoiser on driving logs to capture realistic traffic behaviors, and Stage~2 fine-tunes it with feedback from the world model toward interactive and safety-critical scenarios (Section~\ref{sec:diffusion_model_training}).

    \item \textbf{DDIM Sampling} applies smoothness guidance during reverse denoising, so that simulator controllers can track the generated trajectories when testing the ADS (Section~\ref{sec:guided_sampling}).
\end{itemize}

\subsection{Data Preprocessing}
\label{sec:data_preprocessing}

The data preprocessing module converts driving logs at each reference timestamp $t_0$ into the scene context $\mathcal C=(X_e^-,X_A^-,G,R_e)$ and the logged future trajectories $(X_e^+,X_A^+)$ for model training. Because the generated scenarios are executed in simulators whose road networks and global coordinates differ from those of the driving logs, all trajectory and map data are transformed into the local ego-centric frame defined by the ego vehicle's position and heading at $t_0$~\cite{shi2022motion,zheng2025diffusion}.

\smallskip
\textbf{Trajectory Extraction.} From each scene at $t_0$, we extract two trajectory-level representations.
\begin{itemize}
    \item \emph{Vehicle trajectories.} We select up to $K$ NPCs nearest to the ego vehicle at $t_0$, denoted as the set $A$. The trajectories of the ego vehicle and each NPC in $A$ are split at $t_0$ into historical segments $(X_e^-,X_A^-)$ of $T^-$ steps as model inputs and future segments $(X_e^+,X_A^+)$ of $T^+$ steps as supervision, sampled at $\Delta t=0.1\,\mathrm{s}$, with every vehicle state $(x,y,v,\psi)$ expressed in the ego-centric frame. Since these states are relative to the ego vehicle, they do not depend on the global coordinates of a specific map.
    \item \emph{Ego route.} The ego route $R_e$ describes the planned path of the ego vehicle and is represented as an ordered sequence of $(x,y)$ waypoints in the same ego-centric frame. During training, these waypoints are sampled along the path of the logged ego future trajectory $X_e^+$. During simulation testing, they are taken from the planning module of the ADS.
\end{itemize}

\smallskip
\textbf{Map Extraction.} Map extraction converts the road geometry and traffic signals around the ego vehicle into a vectorized local map $G$ in the ego-centric frame~\cite{shi2022motion,zheng2025diffusion}. Specifically, we select the $N=128$ lanes and intersection lane connectors nearest to the ego vehicle at $t_0$ and represent them as a set of polylines. Each polyline consists of $P=10$ ordered centerline points, and each point records its local coordinates, lane direction, left and right boundary offsets, speed limit, an indicator of whether the polyline is an intersection connector, and the associated traffic light state.

\subsection{World Model}
\label{sec:world_model_training}

We design a latent world model $W_\phi$ to model the ego vehicle's response to candidate NPC trajectories without running costly simulations. Whether candidate trajectories challenge the ADS under test depends on how the ego vehicle reacts to them, whereas existing risk predictors score scenarios from scenario configurations or collected simulation feedback without predicting this reaction~\cite{wang2024dance,yang2026simadfuzz}. Specifically, given the scene context $\mathcal C$ and candidate NPC future trajectories $X_A^+$, $W_\phi$ predicts the ego future trajectory as $\hat X_e^+=W_\phi(\mathcal C,X_A^+)$. Unlike standard motion predictors that forecast $\hat X_e^+$ from $\mathcal C$ alone, $W_\phi$ also takes $X_A^+$ as input, so that $\hat X_e^+$ changes with the NPC maneuvers and remains differentiable with respect to $X_A^+$.

\begin{figure}[htbp]
    \centering
    \includegraphics[width=0.8\linewidth]{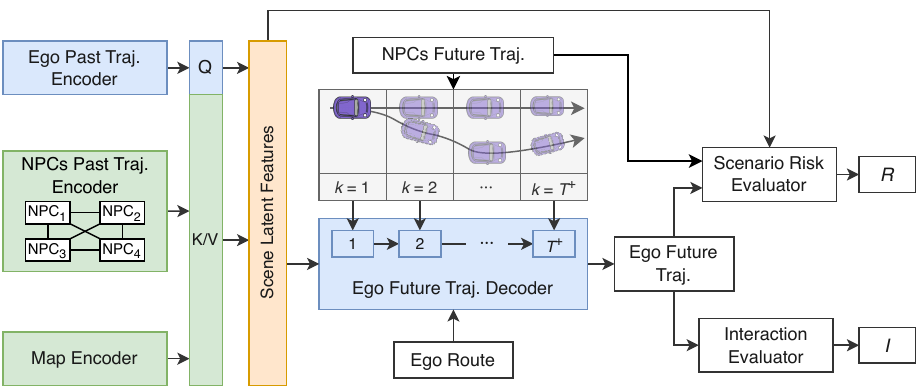}
    \Description{World Model Architecture}
    \caption{World Model Architecture}
    \label{fig:world_model}
\end{figure}

Figure~\ref{fig:world_model} shows the architecture of the world model. First, three encoders transform the historical trajectories and the local road map into scene latent features, and a GRU-based decoder rolls out the ego future trajectory conditioned on the ego route and the NPC future trajectories. Second, based on the predicted ego trajectory, two evaluators compute the scenario risk and the interaction intensity, which are used to guide the diffusion model.

\subsubsection{Conditional Rollout for Ego Trajectory Prediction}

Three Transformer-based encoders process the historical trajectories and the local road map. The ego past trajectory encoder applies temporal self-attention over $X_e^-$ and summarizes the ego motion into an ego token. The NPC past trajectory encoder alternates attention across time steps and across agents over $X_A^-$ to encode the motion of each NPC and the dependencies between vehicles. The map encoder aggregates the $P$ points of each polyline in $G$ into a lane embedding and applies self-attention across lanes. Following attention-based scene encoding~\cite{shi2022motion,zheng2025diffusion}, a multi-head cross-attention layer then takes the ego token as the query and the NPC and lane embeddings as keys and values, and outputs the scene latent features $z_s$.

Given $z_s$, the ego route $R_e$, and candidate NPC trajectories $X_A^+$, the ego trajectory decoder predicts the ego response $\hat X_e^+=(\hat s_1,\dots,\hat s_{T^+})$. A simple decoder could encode the whole candidate $X_A^+$ and regress $\hat X_e^+$ in a single forward pass. However, the predicted ego vehicle would then see the full NPC future at $t_0$ and react to a maneuver (such as a sudden cut-in) before it begins, which underestimates the difficulty of the scenario.

\begin{figure}[htbp]
    \centering
    \includegraphics[width=0.8\linewidth]{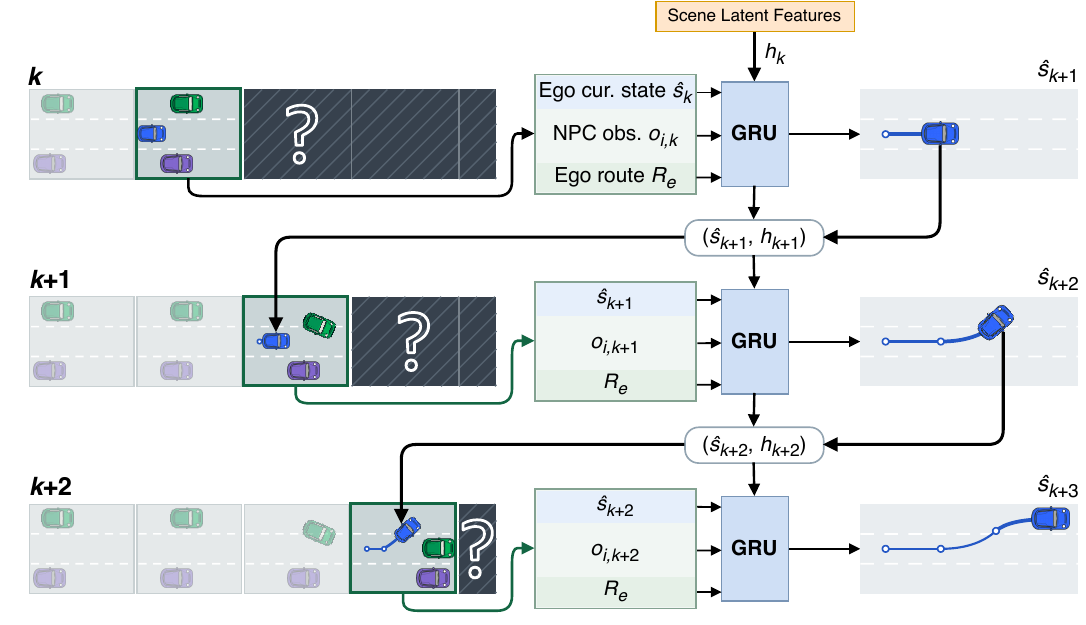}
    \Description{Conditional Rollout of the Ego Trajectory Decoder}
    \caption{Conditional Rollout of the Ego Trajectory Decoder}
    \label{fig:rollout}
\end{figure}

We therefore design the decoder as a GRU-based conditional rollout, as shown in Figure~\ref{fig:rollout}. At $k=0$, the initial GRU hidden state $h_0$ is projected from $z_s$, and $\hat s_0$ is set to the ego state at $t_0$. At each rollout step $k\in\{0,\dots,T^+-1\}$, the ego vehicle is at $\hat s_k$ and receives the NPC observations $\{o_{i,k}\}_{i\in A}$, which express the NPC states up to step $k-\delta$ in the local frame of $\hat s_k$, where $\delta$ is a reaction delay. Later NPC states in the hatched region of Figure~\ref{fig:rollout} are masked out, preventing the ego vehicle from anticipating future maneuvers.

From the hidden state $h_k$, the current ego state $\hat s_k$, the observations $\{o_{i,k}\}_{i\in A}$, and the ego route $R_e$, the GRU updates its hidden state to $h_{k+1}$ and predicts a bounded acceleration and path curvature for the ego vehicle. A kinematic integration step then moves $\hat s_k$ to the next state $\hat s_{k+1}$, and $(\hat s_{k+1},h_{k+1})$ is passed to step $k+1$. In this way, the ego vehicle updates its motion at every step according to the NPC states observed so far. In the cut-in scenario of Figure~\ref{fig:rollout}, the green NPC has not yet entered the ego lane at step $k$, so the ego vehicle drives straight to $\hat s_{k+1}$. At step $k+1$, the cut-in appears in the observation, and the GRU outputs a steering curvature that turns the ego vehicle toward the upper lane. At step $k+2$, the decoder adjusts the curvature again to finish the lane change. Since both the GRU rollout and the kinematic integration are differentiable, gradients from $\hat X_e^+$ can propagate back to $X_A^+$ to guide the diffusion model.

\subsubsection{Scenario Risk Evaluation and Model Training}

The scenario risk evaluator estimates whether a situation remains dangerous after the ego vehicle reacts. Inspired by interaction-aware risk forecasting that accounts for the predicted motion of traffic participants~\cite{liu2026risknet}, it conditions on the predicted ego trajectory $\hat X_e^+$ together with the candidate NPC trajectories $X_A^+$ and the scene latent features $z_s$. Specifically, it encodes each NPC trajectory in $X_A^+$ alongside its relative states with respect to $\hat X_e^+$, applies cross-attention with $z_s$ as the query to aggregate the NPC features, and passes the result through an MLP and a sigmoid layer to output a continuous risk score $R\in(0,1)$.

During world model training, $W_\phi$ takes the logged NPC future trajectories $X_A^+$ as input, whereas during diffusion fine-tuning, it takes candidate trajectories $\hat X_A^+$ from the diffusion model. To supervise the risk evaluator on driving logs, we derive a continuous risk label $y_{\mathrm{col}}=\max(r_{\mathrm{ttc}},r_{\mathrm{dist}})\in[0,1]$ from two safety metrics over the $T^+$ logged future steps, namely the minimum time-to-collision $\mathrm{TTC}_{\min}$ and the minimum distance $d_{\min}$ between the ego vehicle and NPCs~\cite{westhofen2023criticality},
\begin{align}
    r_{\mathrm{ttc}}
      &=\operatorname{clip}\!\left(1-\frac{\mathrm{TTC}_{\min}}{\tau_{\mathrm{ttc}}},0,1\right),
      \label{eq:minttc}\\
    r_{\mathrm{dist}}
      &=\exp\!\left[-\frac{\max(d_{\min}-d_{\mathrm{col}},0)}{\sigma_d}\right],
      \label{eq:mindist}
\end{align}
where $\mathrm{TTC}_{\min}$ is the minimum ratio of center-to-center distance to positive closing speed between the ego vehicle and any NPC, $\tau_{\mathrm{ttc}}$ is the TTC horizon, $d_{\mathrm{col}}$ is the near-contact distance threshold, and $\sigma_d$ controls the decay rate.

Using $(X_e^+,y_{\mathrm{col}})$ from driving logs, we train the world model $W_\phi$ jointly by minimizing
\begin{equation}
    L_{\mathrm{wm}}=\lambda_{\mathrm{traj}}\|\hat X_e^+-X_e^+\|_2^2+\lambda_r\,(R-y_{\mathrm{col}})^2,
    \label{eq:wm_loss}
\end{equation}
where the first term trains the encoders and rollout decoder to match the logged ego future trajectory $X_e^+$, the second term regresses $R$ toward $y_{\mathrm{col}}$, and $\lambda_{\mathrm{traj}}$ and $\lambda_r$ balance the two objectives.

\subsubsection{Counterfactual Interaction Intensity Evaluation}

The scenario risk $R$ estimates how close a scenario is to a collision, but it does not indicate whether the candidate NPC trajectories force the ego vehicle to react. Inspired by conditional behavior prediction~\cite{tolstaya2021identifying}, we therefore use the trained world model $W_\phi$ to compute a complementary interaction intensity $I$ through counterfactual rollout comparison. This metric measures how much the candidate NPC maneuvers alter the motion of the ego vehicle, as illustrated by comparing Figure~\ref{fig:wm_rollout}(b) and (c) with (a).

Specifically, given the same scene context $\mathcal C$, we first roll out the ego trajectory $\hat X_e^+=W_\phi(\mathcal C,X_A^+)$ under the candidate NPC trajectories $X_A^+$. We then construct a non-interactive reference $\bar X_A^+$ in which every NPC in $A$ continues from $t_0$ at constant speed and heading, and run a second rollout to obtain the reference ego trajectory $\bar X_e^+=W_\phi(\mathcal C,\bar X_A^+)$. Let $\hat p_k$ and $\bar p_k$ denote the ego positions at step $k$ in $\hat X_e^+$ and $\bar X_e^+$, respectively. When candidate NPC maneuvers force the ego vehicle to slow down or steer away, $\hat X_e^+$ diverges from $\bar X_e^+$ longitudinally or laterally. We quantify this counterfactual trajectory divergence over the $T^+$ future steps as
\begin{equation}
    I=\tanh\!\left(\frac{1}{\gamma}\max_{1\le k\le T^+}\;\omega_k\,\|\hat p_k-\bar p_k\|_w\right),
    \label{eq:interaction}
\end{equation}
where $\hat p_k-\bar p_k$ is projected onto the heading of $\bar X_e^+$ at step $k$ into longitudinal and lateral offsets $(\Delta x_k,\Delta y_k)$, giving $\|\hat p_k-\bar p_k\|_w=\sqrt{(\Delta x_k/\sigma_{\mathrm{lon}})^2+(\Delta y_k/\sigma_{\mathrm{lat}})^2}$ with $\sigma_{\mathrm{lon}}=2.0\,\mathrm{m}$ and $\sigma_{\mathrm{lat}}=0.5\,\mathrm{m}$ so that lateral steering and longitudinal braking have comparable scales. The weight $\omega_k\in[0,1]$ decays smoothly toward zero once the nearest NPC in $X_A^+$ is more than $2.5\,\mathrm{m}$ from $\bar p_k$, filtering out unrelated ego drift, and $\gamma$ controls how fast the score saturates within $[0,1)$.

\subsection{Diffusion Model}
\label{sec:diffusion_model_training}

\begin{figure}[htbp]
    \centering
    \includegraphics[width=0.5\linewidth]{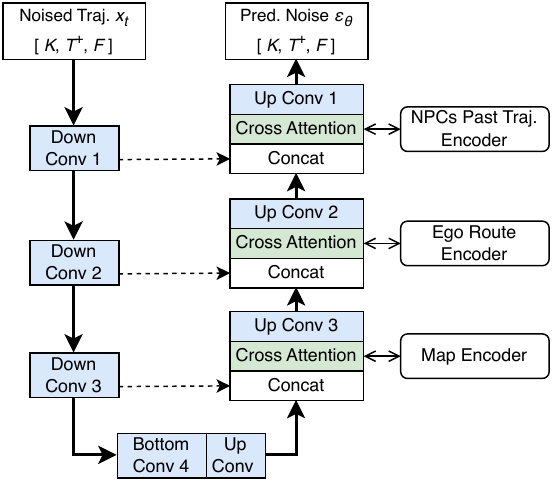}
    \Description{Diffusion Model Architecture}
    \caption{Diffusion Model Architecture}
    \label{fig:diffusion}
\end{figure}

The diffusion model generates the future trajectories $X_A^+$ of all $K$ NPCs conditioned on the generation context $c=(X_A^-,G,R_e)$. As shown in Figure~\ref{fig:diffusion}, the denoiser $\epsilon_\theta(x_t,t,c)$ adopts a temporal U-Net architecture~\cite{ronneberger2015u,janner2022planning} with a contracting path and an expansive path. It takes the noised NPC trajectories $x_t$ of shape $[K,T^+,F]$ at diffusion step $t$ as input, where $F=4$ corresponds to $(x,y,v,\psi)$, and predicts the injected noise of the same shape.

On the contracting path, three downsampling convolutional blocks (Down Conv 1--3) and a bottleneck block (Bottom Conv 4) extract motion features from $x_t$. On the expansive path, each level concatenates the skip connection from the corresponding contracting block, injects context features through cross-attention, and upsamples the features with a convolutional block (Up Conv 3--1).

Specifically, three encoders inject the components of $c$ into the expansive path from the bottom level to the top level. The map encoder extracts lane features from $G$ for the bottom level (Up Conv 3) to align the overall trajectory shape with valid lanes and intersection connectors. Next, the ego route encoder encodes the planned route $R_e$ for the middle level (Up Conv 2) to relate NPC maneuvers to the ego vehicle's path. Then, the NPC past trajectory encoder extracts historical motion features from $X_A^-$ for the top level (Up Conv 1), which has the finest temporal resolution and connects the generated trajectories to the observed NPC states. The map encoder and the NPC past trajectory encoder use the same architectures as those in the world model.

\smallskip
\noindent\textbf{Two-Stage Training.} We train the denoiser $\epsilon_\theta$ in two stages to generate NPC trajectories that are both realistic and safety-critical. In Stage~1, we pretrain $\epsilon_\theta$ on logged NPC future trajectories $X_A^+$ by minimizing the mean squared error (MSE) between the injected Gaussian noise $\epsilon$ and the predicted noise~\cite{ho2020denoising},
\begin{equation}
    L_1=\operatorname{MSE}\bigl(\epsilon,\epsilon_\theta(x_t,t,c)\bigr).
    \label{eq:diffusion_loss_1}
\end{equation}
Through pretraining, the model learns natural driving behaviors from logs, such as lane keeping, speed adjustment, and routine interactions among vehicles.

However, because driving logs consist mostly of routine traffic, the Stage~1 model rarely generates safety-critical interactions with the ego vehicle. To guide the model toward such interactions, in Stage~2 we directly fine-tune the pretrained denoiser~\cite{clark2024draft} with feedback from the frozen world model $W_\phi$. Specifically, at each training step, we reconstruct the clean trajectory estimate $\hat X_A^+$ from $\epsilon_\theta(x_t,t,c)$ and pass $\hat X_A^+$ to $W_\phi$ to compute the scenario risk $R$ and the interaction intensity $I$. We then fine-tune $\epsilon_\theta$ by minimizing
\begin{equation}
    L_2=L_1-\lambda_{\mathrm{risk}}\,R-\lambda_{\mathrm{int}}\,I,
    \label{eq:diffusion_loss_2}
\end{equation}
where $\lambda_{\mathrm{risk}}$ and $\lambda_{\mathrm{int}}$ weight the two feedback terms. Because gradients from $R$ and $I$ backpropagate through the frozen world model to all $K$ NPC trajectories jointly, the fine-tuned denoiser $\epsilon_{\theta^*}$ learns to coordinate NPC maneuvers with the ego route to trigger interactions with the ego vehicle. Meanwhile, retaining $L_1$ in the objective keeps the generated motion close to human driving.

\begin{figure}[htbp]
    \centering
    \includegraphics[width=0.9\linewidth]{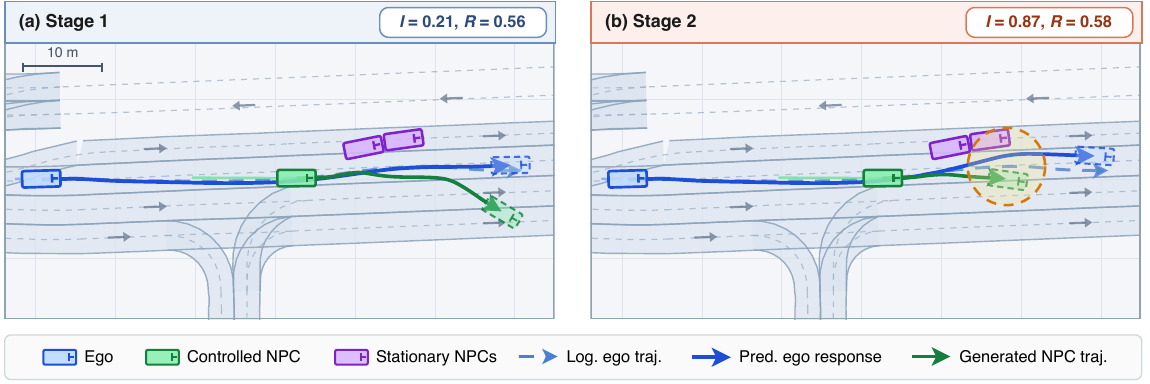}
    \Description{Case Study of Stage 1 and Stage 2 Models on nuPlan Scenario 00866e471fc05920}
    \caption{Case Study of Stage~1 and Stage~2 Models on nuPlan Scenario \texttt{00866e471fc05920}}
    \label{fig:stage1_vs_stage2}
\end{figure}

Figure~\ref{fig:stage1_vs_stage2} compares the two training stages on the nuPlan scenario~\texttt{00866e471fc05920} under the same initial noise. In Figure~\ref{fig:stage1_vs_stage2}(a), with the Stage~1 model, the green lead NPC moves into the right lane and leaves the ego lane clear, so the predicted ego response stays close to the dashed logged trajectory with $I=0.21$ and $R=0.56$. In Figure~\ref{fig:stage1_vs_stage2}(b), with the Stage~2 model, the same lead NPC stays in the ego lane and brakes to a stop next to the two stationary purple vehicles. As a result, the predicted ego vehicle steers sharply to the left through a $2.2\,\mathrm{m}$ gap, and the interaction intensity rises to $I=0.87$ with $R=0.58$. Note that although both cases yield similar risk scores because the ego vehicle passes close to the purple vehicles, the Stage~2 model forces an evasive maneuver from the ego vehicle, making the scenario more effective at exposing unsafe decisions of the ADS.

\subsection{Smoothness-Guided Sampling}
\label{sec:guided_sampling}

Based on the fine-tuned denoiser $\epsilon_{\theta^*}$, we adopt deterministic DDIM sampling~\cite{song2021denoising} for trajectory generation and incorporate smoothness guidance to improve trajectory executability.

At each reverse step $t$, given the clean trajectory estimate $\hat x_0$ reconstructed from $\epsilon_{\theta^*}(x_t,t,c)$, we define a smoothness energy across the NPCs in $A$ as
\begin{equation}
    g(\hat x_0)=\frac{1}{|A|}\sum_{i\in A}\sum_{k}\bigl(\|a_{i,k}\|_2^2+\|j_{i,k}\|_2^2\bigr),
    \label{eq:smoothness_energy}
\end{equation}
where $a_{i,k}$ and $j_{i,k}$ are the acceleration and jerk of NPC $i$ at step $k$ computed from consecutive positions in $\hat x_0$ with $\Delta t=0.1\,\mathrm{s}$. Then, we adjust the standard DDIM update $\operatorname{DDIM}(t,x_t,\epsilon_{\theta^*})$ along the descent direction of $g(\hat x_0)$ as
\begin{equation}
    x_{t-1}=\operatorname{DDIM}(t,x_t,\epsilon_{\theta^*})-\eta_t\,\nabla_{x_t} g(\hat x_0),
    \label{eq:smoothness_guidance}
\end{equation}
where $\nabla_{x_t} g(\hat x_0)$ is the gradient of $g(\hat x_0)$ with respect to $x_t$, and $\eta_t$ is the guidance step size.

After sampling, the generated NPC future trajectories are transformed from the ego-centric frame back to global coordinates and passed to the vehicle controllers for simulation testing.

\section{Evaluation}
\label{sec:evaluation}

To evaluate {\tool}, we conduct experiments in the CARLA simulator~\cite{dosovitskiy2017carla} on two ADSs, the end-to-end InterFuser~\cite{shao2023safety} and the modular Autoware~\cite{autoware2026}. Our evaluation aims to answer the following three research questions.

\smallskip
\textbf{RQ1:} Can {\tool} generate safety-critical scenarios to trigger more violations of the ADS under test than the baselines?

\textbf{RQ2:} Can the world model accurately predict ego responses and provide reliable risk and interaction guidance for scenario generation?

\textbf{RQ3:} How do two-stage diffusion training and smoothness-guided sampling affect the generated NPC trajectories?

\subsection{Baselines and ADS Under Test}

\textbf{Baselines.} We compare {\tool} with two search-based fuzzers, DriveFuzz~\cite{drivefuzz2022} and TM-Fuzzer~\cite{lin2024tmfuzzer}, and two learning-based generators, ChatScene~\cite{zhang2024chatscene} and DiffScene~\cite{xu2025diffscene}. DriveFuzz mutates vehicle spawn and destination points along with several NPC maneuvers, and uses a driving-quality score to guide mutation. TM-Fuzzer relies on a traffic manager to dynamically spawn and control NPCs during simulation, similar to {\tool}, but does not model how the ego vehicle responds. Among the learning-based methods, ChatScene uses an LLM to assemble Scenic~\cite{fremont2019scenic} scripts from a domain snippet database. DiffScene, the baseline most similar to ours, guides a diffusion trajectory generator with adversarial objectives during reverse denoising.

\textbf{ADS Under Test.} We select InterFuser~\cite{shao2023safety} and Autoware~\cite{autoware2026} as the two ADSs under test. InterFuser is a top-ranking end-to-end ADS on the CARLA Leaderboard that fuses camera and LiDAR inputs to output control actions. Autoware is an open-source modular stack with separate perception, prediction, planning, and control modules, and has been deployed in the real world.

\subsection{Experimental Setup}

\textbf{Dataset.} We use the nuPlan dataset~\cite{karnchanachari2024nuplan}, which contains over 1,200 hours of human driving logs from four cities across the United States and Asia. Following DiffusionPlanner~\cite{zheng2025diffusion}, we use its split of 13,180 driving logs covering 75 scenario types, including high lateral acceleration, unprotected turns, etc.

\textbf{Hyperparameters.} Table~\ref{tab:hyperparams} lists the main hyperparameters across the four modules of {\tool}. We train the world model for 30 epochs, train the diffusion model for 40 epochs in Stage~1, and fine-tune it for 8 epochs in Stage~2. For the loss weights of the diffusion model, we set $\lambda_{\mathrm{risk}}=0.095$ and $\lambda_{\mathrm{int}}=0.025$, tuned on the training split to balance reward strength against the pretrained prior and prevent over-optimization~\cite{fan2023dpok,clark2024draft}. For the loss weight $\lambda_r$ of the world model, we discuss its impact in RQ2.

\begin{table}[ht]
\centering
\caption{Hyperparameters of {\tool}}
\label{tab:hyperparams}
\small
\renewcommand{\arraystretch}{1.15}
\setlength{\tabcolsep}{8pt}
\begin{tabular}{ll}
\toprule
Module & Hyperparameters \\
\midrule
Data Preprocessing & $T^-=20$, $T^+=80$, $N=128$, $P=10$, $K=4$ \\
World Model & $\delta=3$, $\tau_{\mathrm{ttc}}=3\,\mathrm{s}$, $d_{\mathrm{col}}=2\,\mathrm{m}$, $\sigma_d=2.0\,\mathrm{m}$, $\gamma=2.0$, $\lambda_{\mathrm{traj}}=1.0$, $\lambda_r=0.4$ \\
Diffusion Model & 200 diffusion steps, $\lambda_{\mathrm{risk}}=0.095$, $\lambda_{\mathrm{int}}=0.025$ \\
DDIM Sampling & 50 steps, $\eta_t=0.03$ \\
\bottomrule
\end{tabular}
\end{table}

\textbf{Simulation Settings.} We select Town01 and Town03 in CARLA as our simulation maps. Town01 is a small town with T-junctions and straight roads, while Town03 is an urban map with intersections, roundabouts, and multi-lane highways. For each map and ADS, every method generates 100 scenarios per run, each with a 180-second timeout. {\tool} and DiffScene use the same PID controller to track generated NPC trajectories, while the other baselines use their built-in NPC controllers. To reduce randomness, each experiment is repeated three times, and the average results are reported. All experiments run on a workstation with Ubuntu 22.04 LTS, NVIDIA GeForce RTX 3090 GPUs, and 64 GB of memory.

\subsection{Evaluation Metrics}

We evaluate generated scenarios with three metrics, i.e., valid collision rate for safety-criticality, symmetric segment-path distance (SSPD) for realism, and L2 trajectory error for executability.

\textbf{Valid Collision Rate.} We measure safety-criticality using collisions between the ego vehicle and NPCs recorded by CARLA's collision sensor. To exclude collisions caused by NPCs, we apply kinematic collision filtering using the vehicles' relative poses, speeds, and lateral shifts~\cite{yang2026empirical}. Specifically, a collision is discarded if an NPC strikes a stopped ego vehicle, rear-ends or sideswipes it from behind, or cuts in within $5.5\,\mathrm{m}$ in the last $1\,\mathrm{s}$ before impact, retaining only collisions where a moving ego vehicle fails to brake or yield in time.

\textbf{SSPD.} We measure realism by computing the minimum SSPD~\cite{besse2016review,xu2025diffscene} between each generated NPC trajectory and all trajectories in the nuPlan test split. SSPD captures geometric similarity in trajectory shape, where a smaller value indicates paths closer to natural driving.

\textbf{L2 Trajectory Error.} We measure executability as the mean per-step L2 position error between each generated NPC trajectory and the trajectory executed by the PID controller in CARLA. A smaller error indicates that the generated trajectory is easier for the controller to track.

\subsection{Results and Analysis}

\subsubsection{RQ1: Testing Effectiveness}

\begin{figure}[htbp]
    \centering
    \includegraphics[width=0.8\linewidth]{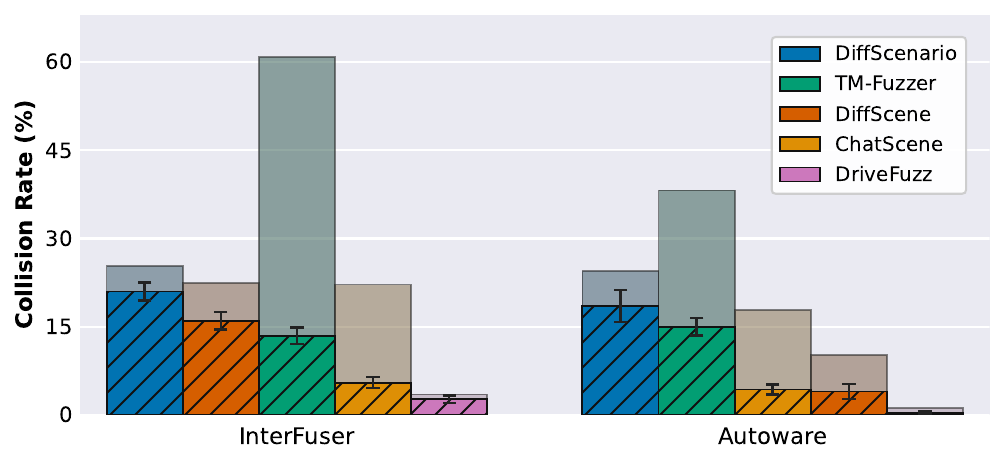}
    \Description{Collision Rates on InterFuser and Autoware}
    \caption{Collision Rates on InterFuser and Autoware}
    \label{fig:rq1}
\end{figure}

We first compare {\tool} with the baselines on both ADSs in Town01 and Town03. In Figure~\ref{fig:rq1}, the shaded and hatched bars denote the raw and valid collision rates, respectively.

As shown in Figure~\ref{fig:rq1}, {\tool} achieves the highest valid collision rates of 21.00\% on InterFuser and 18.50\% on Autoware. Compared with the strongest baseline on each ADS, namely DiffScene at 16.00\% on InterFuser and TM-Fuzzer at 15.00\% on Autoware, {\tool} improves the valid collision rate by 31.25\% and 23.33\%, respectively.

Furthermore, Figure~\ref{fig:rq1} shows a large gap between raw and valid collision rates for the baselines. Although TM-Fuzzer produces the highest raw collision rates on both ADSs, 77.81\% of its collisions on InterFuser and 60.70\% on Autoware are false positives, and DiffScene and ChatScene also have false-positive rates of 28.89\%--75.70\%. These false positives occur because TM-Fuzzer and DiffScene frequently generate aggressive maneuvers that ignore traffic rules or ego reactions, while ChatScene executes predefined Scenic scripts that do not adapt even after the ADS yields or brakes to a stop, causing NPCs to crash into the ego vehicle. By contrast, {\tool} achieves the lowest false-positive rates among all methods at 17.11\% on InterFuser and 24.49\% on Autoware, reducing the effort required to inspect and discard collisions that do not reveal ADS faults.

\begin{figure}[htbp]
    \centering
    \begin{subfigure}[b]{0.49\linewidth}
        \centering
        \includegraphics[width=\linewidth]{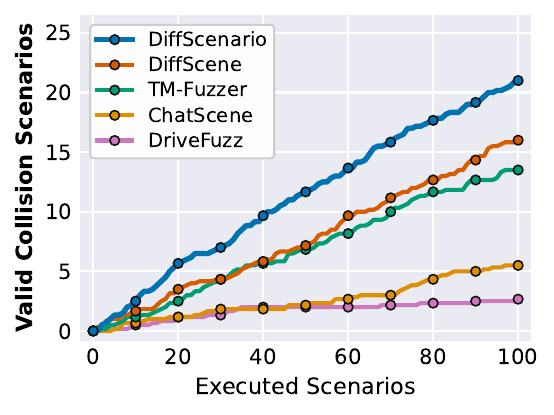}
        \caption{InterFuser}
        \label{fig:rq1_eff_if}
    \end{subfigure}\hfill
    \begin{subfigure}[b]{0.49\linewidth}
        \centering
        \includegraphics[width=\linewidth]{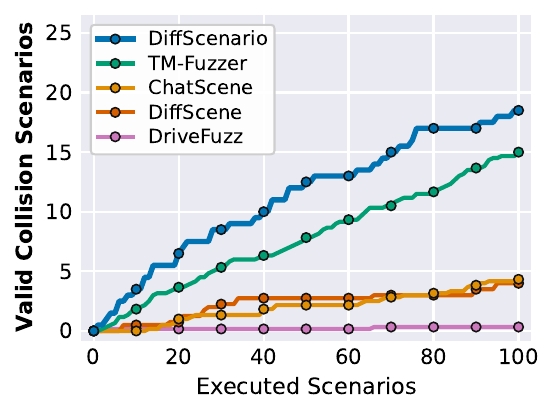}
        \caption{Autoware}
        \label{fig:rq1_eff_aw}
    \end{subfigure}
    \Description{Cumulative Valid Collision Scenarios Over Executed Scenarios}
    \caption{Cumulative Valid Collision Scenarios Over Executed Scenarios}
    \label{fig:rq1_efficiency}
\end{figure}

Figure~\ref{fig:rq1_efficiency} shows the growth of valid collision scenarios over the 100 executed scenarios, where {\tool} triggers valid collisions faster than all baselines across the testing budget. Specifically, after 50 executed scenarios, {\tool} triggers 11.67 valid collisions on InterFuser and 12.50 on Autoware, compared with 7.17 for the strongest baseline DiffScene in Figure~\ref{fig:rq1_efficiency}(a) and 7.83 for TM-Fuzzer in Figure~\ref{fig:rq1_efficiency}(b). In addition, trajectory sampling takes $1.21\,\mathrm{s}$ on average per generation, which is small compared with executing a scenario with a 180-second timeout.

\begin{figure}[htbp]
    \centering
    \includegraphics[width=0.95\linewidth]{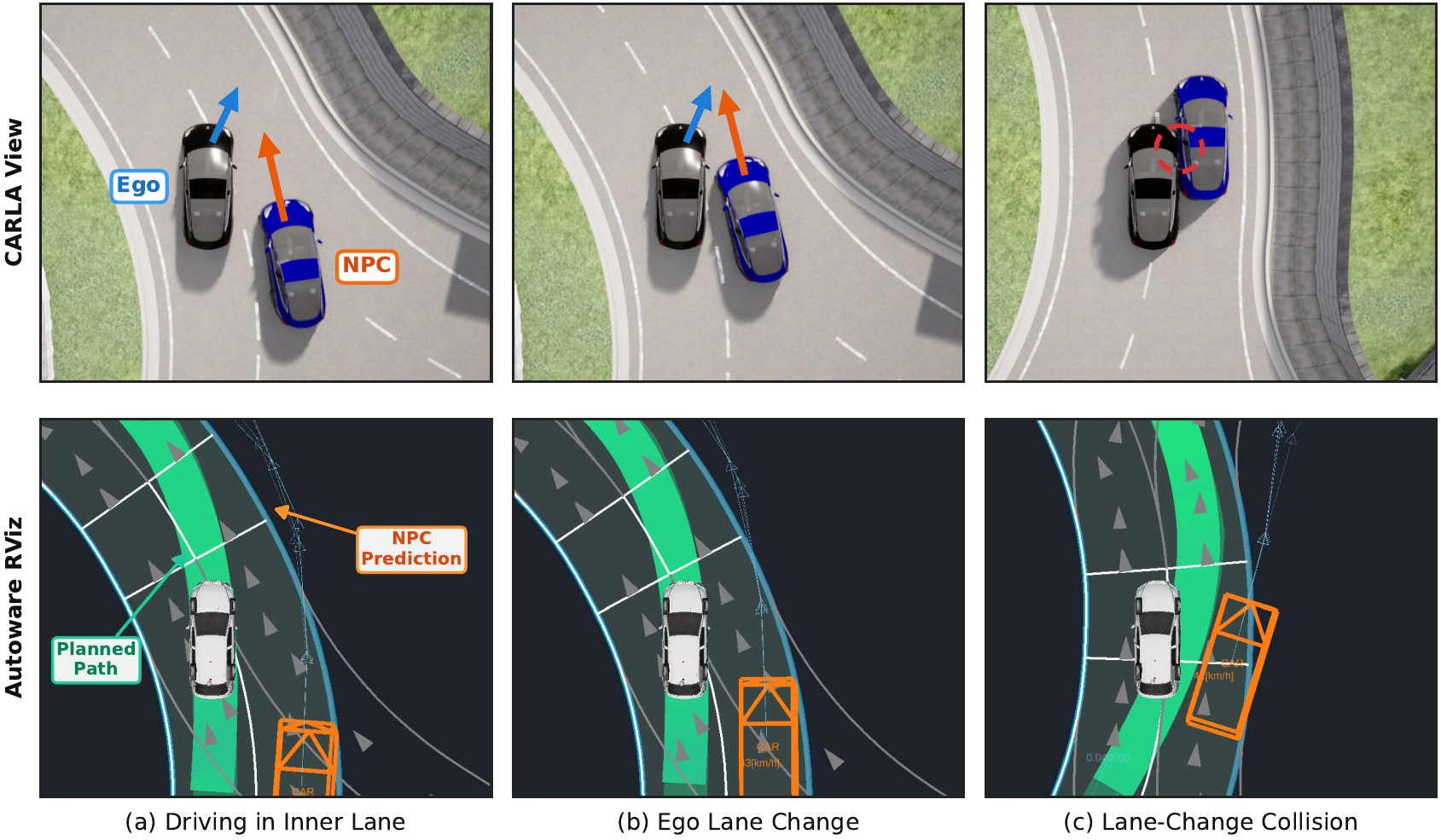}
    \Description{Collision Case on Autoware at a Roundabout}
    \caption{Collision Case on Autoware at a Roundabout}
    \label{fig:rq1_autoware_case}
\end{figure}

Figure~\ref{fig:rq1_autoware_case} shows a collision case on Autoware at a roundabout. In Figure~\ref{fig:rq1_autoware_case}(a), the black ego vehicle controlled by Autoware drives in the inner lane and plans a lane-change path into the outer lane, while {\tool} controls a blue NPC vehicle approaching from the rear right in the outer lane. In Figure~\ref{fig:rq1_autoware_case}(b), as the ego vehicle steers toward the outer lane, the NPC continues driving along its lane. Although Autoware tracks the NPC, it fails to accurately perceive its location and predict its trajectory, so the ego vehicle does not abort the lane change. Therefore, as shown in Figure~\ref{fig:rq1_autoware_case}(c), Autoware continues crossing into the outer lane instead of yielding to the nearby NPC, resulting in a front-right collision that exposes a failure in its perception or prediction module.

\begin{tcolorbox}[]
\textbf{Answer to RQ1:} {\tool} achieves higher valid collision rates than all baselines on both the end-to-end and the modular ADS, maintains a low false-positive rate, and triggers valid collisions efficiently.
\end{tcolorbox}

\subsubsection{RQ2: World Model Evaluation}

We evaluate the world model from three aspects, i.e., its conditional ego trajectory prediction accuracy on nuPlan, the guidance effect of its risk and interaction feedback on Stage~2 fine-tuning, and the relation between its predicted risk scores and collision outcomes in CARLA.

\begin{figure}[htbp]
    \centering
    \includegraphics[width=0.70\linewidth]{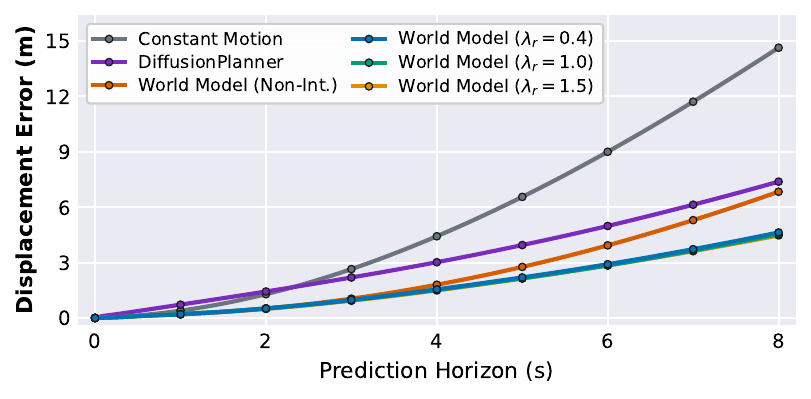}
    \Description{Ego Trajectory Prediction Error on nuPlan}
    \caption{Ego Trajectory Prediction Error on nuPlan}
    \label{fig:rq2_horizon}
\end{figure}

\textbf{Ego Trajectory Prediction.} Figure~\ref{fig:rq2_horizon} evaluates the world model over the $8\,\mathrm{s}$ prediction horizon on 2,000 scenes randomly selected from the nuPlan test split, comparing it against DiffusionPlanner~\cite{zheng2025diffusion} and two non-interactive baselines: Constant Motion, which extrapolates the ego vehicle forward at constant speed and heading, and World Model (Non-Interactive), which uses the same trained world model but replaces future NPC trajectories with constant-motion NPC extrapolations. To assess sensitivity to the risk weight $\lambda_r$, we also report the results of the world model with $\lambda_r\in\{0.4,1.0,1.5\}$.

As shown in Figure~\ref{fig:rq2_horizon}, methods that do not condition on future NPC trajectories accumulate larger errors over the $8\,\mathrm{s}$ horizon, with Constant Motion and DiffusionPlanner reaching $14.63\,\mathrm{m}$ and $7.38\,\mathrm{m}$ at $8\,\mathrm{s}$, respectively. World Model (Non-Interactive) stays close to our world model in the first $2\,\mathrm{s}$, where constant-motion extrapolation approximates short-term NPC motion, but its error grows to $6.83\,\mathrm{m}$ at $8\,\mathrm{s}$ as real NPC maneuvers deviate over time. Conditioned on the logged NPC futures with $\lambda_r=0.4$, our world model reduces the $8\,\mathrm{s}$ error to $4.63\,\mathrm{m}$, which is 37.3\% lower than DiffusionPlanner and 32.2\% lower than World Model (Non-Interactive). Moreover, across $\lambda_r\in\{0.4,1.0,1.5\}$, the three world model curves overlap closely within $4.47$--$4.63\,\mathrm{m}$ at $8\,\mathrm{s}$. On the validation split, $\lambda_r=0.4$ achieves a higher F1 score of 82.6\% versus 79.1\% at $\lambda_r=1.5$ on high-risk scenes with $y_{\mathrm{col}}\ge 0.5$, so we set $\lambda_r=0.4$.

\begin{figure}[htbp]
    \centering
    \includegraphics[width=0.8\linewidth]{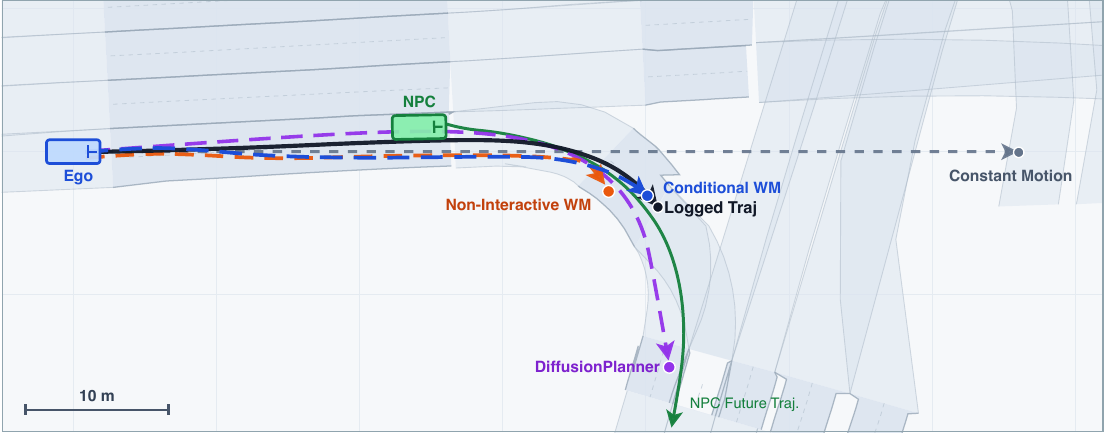}
    \Description{Ego Trajectory Predictions in a nuPlan Right-Turn Scenario}
    \caption{Ego Trajectory Predictions in a nuPlan Right-Turn Scenario}
    \label{fig:rq2_ego}
\end{figure}

Figure~\ref{fig:rq2_ego} illustrates the predicted trajectories in a right-turn scenario where the blue ego vehicle follows a turning green lead NPC. Constant Motion continues straight off the corner, while DiffusionPlanner predicts an overly fast and deep turn because it does not condition on future NPC trajectories. World Model (Non-Interactive) extrapolates the lead NPC straight ahead without observing its subsequent turn, so the predicted ego vehicle slows at the corner entrance without completing the maneuver. Conditioned on the lead NPC's unfolding right turn, our world model rolls out the ego trajectory step by step and stays closest to the logged ground truth.

\begin{figure}[htbp]
    \centering
    \includegraphics[width=0.78\linewidth]{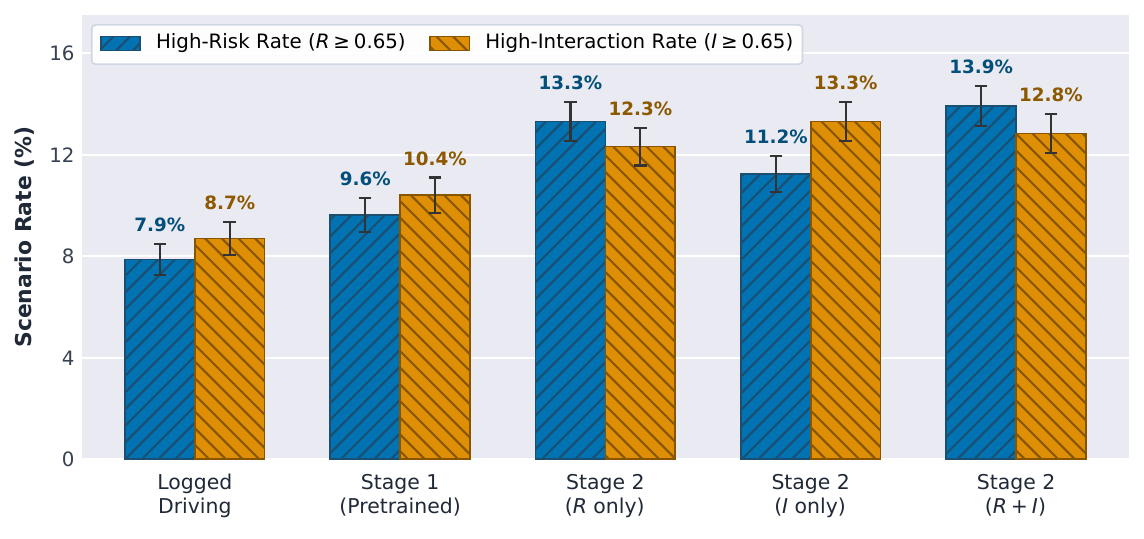}
    \Description{Comparison of Risk and Interaction Guidance for Diffusion Model Fine-Tuning}
    \caption{Comparison of Risk and Interaction Guidance for Diffusion Model Fine-Tuning}
    \label{fig:rq2_guidance}
\end{figure}

\textbf{Risk and Interaction Guidance.} Next, we evaluate whether the world model feedback guides diffusion fine-tuning toward risky and interactive NPC trajectories. Given the same scene histories on 2,000 nuPlan scenes, we use the frozen world model to score NPC trajectories from five sources, i.e., the logged NPC trajectories (Logged Driving), the pretrained Stage~1 model, and three Stage~2 variants fine-tuned with risk alone ($R$ only), interaction alone ($I$ only), and both objectives ($R+I$). Figure~\ref{fig:rq2_guidance} compares their high-risk scenario rates ($R \ge 0.65$) and high-interaction scenario rates ($I \ge 0.65$).

As shown in Figure~\ref{fig:rq2_guidance}, both Logged Driving and the pretrained Stage~1 model remain below 11\% on the two metrics, since safety-critical interactions are rare in human driving logs and unguided diffusion sampling only slightly increases trajectory diversity. After Stage~2 fine-tuning, optimizing a single objective mainly improves its corresponding metric. Combining both signals ($R+I$) further raises the high-risk rate to 13.9\% while maintaining a 12.8\% high-interaction rate, indicating that risk and interaction feedback provide complementary guidance toward safety-critical interactions.

\textbf{Collision Outcomes Across Predicted Risk Scores.} Finally, we examine whether scenarios with higher predicted risk scores result in more valid collisions in CARLA. For each scenario executed by {\tool} in Town03, we compute the average risk score $\bar{R}$ predicted by the frozen world model across generations. On each ADS, we sort the scenarios by $\bar{R}$ into three equal-sized groups (Low, Medium, and High) and report the collided scenario ratio within each group, i.e., the percentage of scenarios that result in a valid collision.

\begin{figure}[htbp]
    \centering
    \includegraphics[width=0.6\linewidth]{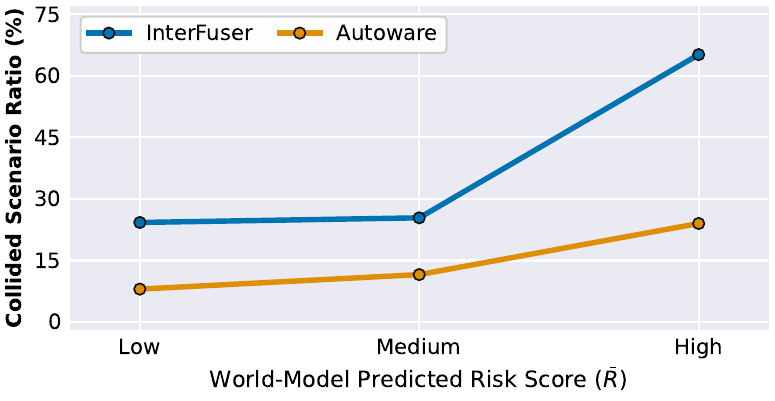}
    \Description{Collided Scenario Ratio Across Predicted Risk Groups in CARLA}
    \caption{Collided Scenario Ratio Across Predicted Risk Groups in CARLA}
    \label{fig:rq2_risk_carla}
\end{figure}

As shown in Figure~\ref{fig:rq2_risk_carla}, the collided scenario ratio increases with the predicted risk score $\bar{R}$ on both ADSs, particularly when moving into the High group, where the ratio reaches 65.2\% on InterFuser compared with 24.2\% in the Low group, and 24.0\% on Autoware compared with 8.0\% in the Low group. This indicates that the risk scores learned from driving logs remain informative for exposing valid collisions in CARLA.

\begin{tcolorbox}[]
\textbf{Answer to RQ2:} Conditioned on future NPC trajectories, the world model accurately predicts ego responses, guides Stage~2 fine-tuning toward high-risk and interactive scenarios, and yields risk scores aligned with valid collisions in CARLA.
\end{tcolorbox}

\subsubsection{RQ3: Ablation Study}

We investigate how two-stage diffusion training and smoothness-guided DDIM sampling affect the generated NPC trajectories. We compare {\tool}, its three variants, and DiffScene on InterFuser in Town03, whose intersections, roundabouts, and multi-lane roads involve frequent multi-vehicle interactions. Stage~1 uses the pretrained diffusion model trained on driving logs only, and Stage~2 (w/o $I$) fine-tunes Stage~1 with scenario risk $R$ alone, both with smoothness guidance enabled. Stage~2 (w/o Smooth.) fine-tunes Stage~1 with both $R$ and $I$ but disables smoothness guidance during sampling. Table~\ref{tab:rq3} summarizes the valid collision rate, SSPD, and L2 trajectory error of each method.

\begin{table}[ht]
\centering
\caption{Comparison of {\tool} Variants and DiffScene}
\label{tab:rq3}
\small
\renewcommand{\arraystretch}{1.15}
\setlength{\tabcolsep}{6pt}
\begin{tabular}{l ccc}
\toprule
\textbf{Method} & \textbf{Valid Collision Rate $\uparrow$} & \textbf{SSPD $\downarrow$} & \textbf{L2 Traj. Error (m) $\downarrow$} \\
\midrule
Stage 1                   & 13.67\%          & \textbf{0.07} & \textbf{0.82} \\ \midrule
Stage 2 (w/o $I$)         & 35.67\%          & 0.10          & 1.49 \\
Stage 2 (w/o Smooth.)     & 30.67\%          & 0.16          & 1.76 \\
{\tool}                   & \textbf{37.67\%} & 0.10          & 1.52 \\ \midrule
DiffScene                 & 19.67\%          & 1.26          & 4.10 \\
\bottomrule
\end{tabular}
\end{table}

As shown in Table~\ref{tab:rq3}, Stage~1 achieves the lowest SSPD of $0.07$ and L2 trajectory error of $0.82\,\mathrm{m}$, but its valid collision rate is only 13.67\% since routine traffic rarely places the ego vehicle in dangerous situations. Fine-tuning raises the valid collision rate across all Stage~2 variants to 30.67\%--37.67\%, outperforming both Stage~1 and DiffScene at 19.67\%. Within Stage~2, adding interaction guidance $I$ over Stage~2 (w/o $I$) increases the valid collision rate from 35.67\% to 37.67\%. This moderate gain is likely because scenario risk $R$ is already evaluated on the predicted ego response and thus covers many interactive situations, while adding $I$ further encourages maneuvers that force the ego vehicle to react.

Meanwhile, generating safety-critical maneuvers increases the L2 trajectory error over Stage~1, as sharper speed and steering changes are harder for the PID controller to track. Even so, all Stage~2 variants keep lower SSPD and L2 trajectory error than DiffScene, which applies adversarial gradients during sampling. Comparing {\tool} with Stage~2 (w/o Smooth.), smoothness guidance reduces SSPD and lowers the L2 trajectory error, which raises the valid collision rate from 30.67\% to 37.67\% as the planned interactions are tracked more accurately in simulation.

\begin{figure}[htbp]
    \centering
    \begin{subfigure}[b]{0.488\linewidth}
        \centering
        \includegraphics[width=\linewidth]{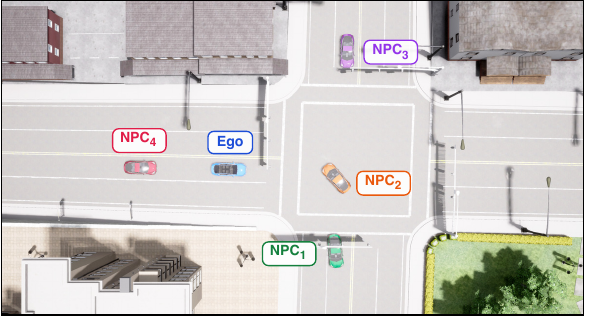}
        \caption{Initial Scene}
        \label{fig:rq3_traj_a}
    \end{subfigure}\hfill
    \begin{subfigure}[b]{0.488\linewidth}
        \centering
        \includegraphics[width=\linewidth]{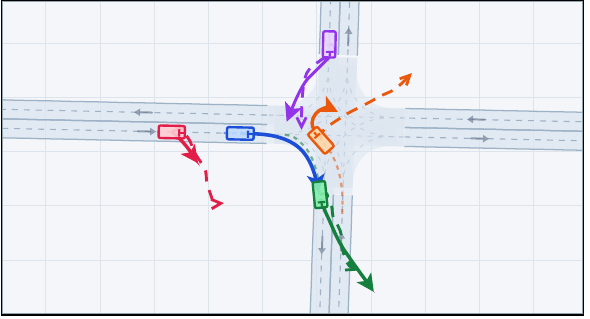}
        \caption{DiffScene}
        \label{fig:rq3_traj_b}
    \end{subfigure}

    \medskip

    \begin{subfigure}[b]{0.488\linewidth}
        \centering
        \includegraphics[width=\linewidth]{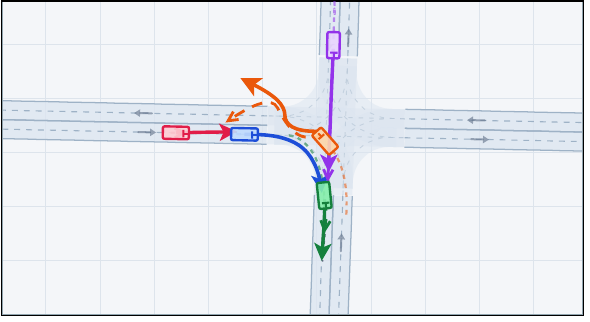}
        \caption{Stage~2 (w/o Smooth.)}
        \label{fig:rq3_traj_c}
    \end{subfigure}\hfill
    \begin{subfigure}[b]{0.488\linewidth}
        \centering
        \includegraphics[width=\linewidth]{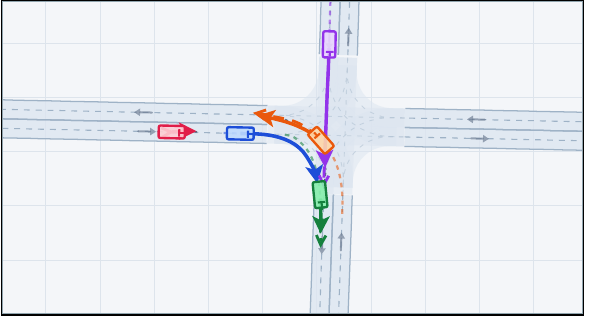}
        \caption{DiffScenario}
        \label{fig:rq3_traj_d}
    \end{subfigure}
    \Description{Comparison of Generated and Executed Trajectories at an Intersection}
    \caption{Comparison of Generated and Executed Trajectories at an Intersection}
    \label{fig:rq3_traj}
\end{figure}

Figure~\ref{fig:rq3_traj} compares the generated (dashed) and PID-executed (solid) trajectories at an intersection, starting from the initial scene with the blue ego vehicle and four controlled NPCs in Figure~\ref{fig:rq3_traj}(a). In Figure~\ref{fig:rq3_traj}(b), DiffScene pushes the purple NPC$_3$ across the centerline against traffic rules and generates an abrupt trajectory for the orange NPC$_2$ that deviates largely during PID tracking. In Figure~\ref{fig:rq3_traj}(c), without smoothness guidance, the generated left turn of NPC$_2$ is too sharp, causing the vehicle to overshoot out of the lane. By contrast, in Figure~\ref{fig:rq3_traj}(d), {\tool} generates smooth trajectories that the PID controller tracks closely for all four NPCs.

\begin{tcolorbox}[]
\textbf{Answer to RQ3:} Two-stage training with world model feedback increases valid collisions while preserving trajectory realism, and smoothness-guided sampling lowers controller tracking error so that planned interactions execute accurately in simulation.
\end{tcolorbox}

\subsection{Threats to Validity}

\subsubsection{Internal Validity}
Threats to internal validity mainly relate to the implementation of {\tool} and randomness in simulation testing. We process the dataset with the official nuPlan toolkit, implement the world model and diffusion model in PyTorch, and run simulation experiments in CARLA. To reduce implementation errors and random bias, we conduct peer code reviews, run multiple scenarios and repeated trials across maps and ADSs, and open-source our implementation for community reproduction.

\subsubsection{External Validity}
Threats to external validity relate to the generalizability of our results, mainly due to the gap between real-world training data and virtual simulation. We reduce this gap through ego-centric coordinate transformation, which removes dependence on global coordinates and helps our models generalize across different maps. In addition, we train on 13,180 nuPlan logs and evaluate {\tool} on two ADSs with different architectures and on two CARLA maps with different road structures to validate the generalization of our method.

\subsubsection{Construct Validity}
Threats to construct validity relate to the suitability of our evaluation metrics. To reduce this threat, we adopt widely used metrics from prior studies on ADS testing and motion forecasting. Specifically, we measure safety-criticality with the collision rate~\cite{zhang2024chatscene} after kinematic collision filtering~\cite{yang2026empirical} applied consistently across all methods, trajectory realism with SSPD~\cite{besse2016review,xu2025diffscene}, and executability with the L2 tracking error between generated and PID-executed trajectories. For the world model, we evaluate conditional ego prediction using the displacement error over the prediction horizon on nuPlan~\cite{karnchanachari2024nuplan,dauner2023parting}, and validate its risk and interaction feedback through both fine-tuning variants and collision outcomes in CARLA.

\section{Related Work}
\label{sec:related_work}

\subsection{Scenario Generation for ADS Testing}

Scenario generation methods aim to construct test cases that expose safety violations of ADSs~\cite{tang2023survey,ding2023survey}. Existing approaches can be broadly grouped into search-based and learning-based methods.

Search-based methods represent a scenario with configurable parameters, such as the spawn and destination points of the ego vehicle and the maneuvers of nearby NPCs, and then explore the parameter space via evolutionary algorithms or fuzzing. Their search process consists of scenario evaluation, selection, and mutation. Approaches such as AV-Fuzzer~\cite{li2020avfuzzer}, DriveFuzz~\cite{drivefuzz2022}, and scenoRITA~\cite{huai2023scenorita} execute candidate scenarios in a simulator, compute fitness scores from simulation feedback to assess scenario risk, and select promising seeds for mutation. Furthermore, BehAVExplor~\cite{cheng2023behavexplor} uses the behavior diversity of the ego vehicle to avoid redundant test cases, and Chen et al.~\cite{chen2026c2cfuzz} search for traffic conflicts and then mutate them into collisions to explore beyond near-collision scenarios. Meanwhile, TM-Fuzzer~\cite{lin2024tmfuzzer} dynamically inserts and removes NPCs during simulation to increase interactions with the ego vehicle. To reduce costly simulation runs, surrogate-assisted methods, including SAMOTA~\cite{haq2022samota}, ScenarioFuzz~\cite{wang2024dance}, SimADFuzz~\cite{yang2026simadfuzz}, and PtoP~\cite{liang2026ptop}, train models on collected execution data to predict scenario risk and use the predictions to guide scenario selection or mutation. However, search-based methods either depend on expensive simulations to observe vehicle interactions or use surrogates that score candidates without predicting how the ego vehicle responds, and their NPC behaviors rely on limited scripted or rule-based maneuvers.

Learning-based methods generate scenarios from domain knowledge or driving logs to improve traffic realism. ChatScene~\cite{zhang2024chatscene}, LeGEND~\cite{tang2024legend}, and TARGET~\cite{deng2025target} use LLMs to generate scenarios from natural language descriptions, accident reports, or traffic rules. Specifically, ChatScene retrieves Scenic~\cite{fremont2019scenic} snippets from a predefined database to control NPC behaviors, whereas LeGEND and TARGET parse accident reports or traffic regulations into intermediate representations and convert them into executable scenarios. Because NPC behaviors are generated from discrete script templates, these methods restrict maneuver diversity and lack fine-grained control over continuous vehicle trajectories.

To generate continuous vehicle trajectories, other learning-based studies use diffusion models to learn multimodal trajectory distributions from driving logs~\cite{jiang2023motiondiffuser,zhong2023ctg}. Building on pretrained diffusion models, several methods guide reverse denoising toward safety-critical scenarios through adversarial objectives. DiffScene~\cite{xu2025diffscene} optimizes distance-based safety, functionality, and road constraint objectives within perturbation budgets, AdvDiffuser~\cite{xie2024advdiffuser} encodes historical scene graphs and guides denoising with a learned collision reward model, and SAFE-SIM~\cite{chang2024safesim} integrates collision cost gradients into rollouts to control NPC aggressiveness. Meanwhile, CounterScene~\cite{jing2026counterscene} models inter-vehicle dependencies with a causal interaction graph and applies counterfactual guidance during denoising to narrow spatial and temporal margins between a critical NPC and the ego vehicle. However, these adversarial objectives directly optimize proximity or collision targets without evaluating whether a scenario remains risky after the ego vehicle responds.

In contrast, {\tool} generates continuous NPC trajectories with a diffusion model and considers interactions between the ego vehicle and NPCs through a world model. Furthermore, instead of applying adversarial gradients during reverse sampling, which can distort natural motion and degrade controller tracking, {\tool} optimizes the diffusion model through fine-tuning and uses guidance during sampling to maintain trajectory smoothness.

\subsection{World Models in Autonomous Driving}

World models learn environment dynamics from historical observations and predict how driving scenes evolve over time~\cite{ding2025understanding}. In autonomous driving, one group of studies treats world models as neural simulators or environments for policy training. For example, TrafficBots~\cite{zhang2023trafficbots} formulates multi-agent traffic simulation as a world model conditioned on agent destinations and behavioral styles, and Think2Drive~\cite{li2024think2drive} trains a driving policy inside the compact latent space of a learned environment model. Another group uses world models as predictive backbones for end-to-end driving. For instance, Drive-WM~\cite{wang2024drivewm} and World4Drive~\cite{zheng2025world4drive} predict future multiview videos or latent scene representations to evaluate candidate ego trajectories and assist motion planning.

World models can roll out how a scene evolves under given conditions. {\tool} uses this conditional rollout capability to evaluate candidate scenarios. Conditioned on candidate NPC trajectories, our world model predicts how the ego vehicle responds and estimates the scenario risk and interaction intensity to guide diffusion fine-tuning toward safety-critical scenarios.

\section{Conclusion}
\label{sec:conclusion}

In this paper, we presented {\tool}, an interaction-aware framework that generates realistic, safety-critical, and executable scenarios for simulation-based ADS testing. {\tool} uses a latent world model to roll out ego responses to candidate NPC trajectories and evaluate both scenario risk and counterfactual interaction intensity. These two signals fine-tune a diffusion model pretrained on driving logs toward safety-critical interactions, while smoothness-guided sampling keeps the generated trajectories trackable by simulator controllers. Experiments on InterFuser and Autoware in CARLA show that {\tool} outperforms search-based and learning-based baselines in both valid collision rate and testing efficiency, while maintaining the lowest false-positive rates by accounting for ego responses. Further analysis shows that fine-tuning with the world model improves the ability to generate risky scenarios, and smoothness guidance enhances trajectory executability so that the intended interactions occur accurately in simulation.

In future work, we plan to leverage the NPC trajectories generated by {\tool} for root-cause analysis of ADS perception and prediction modules to uncover potential safety vulnerabilities.

\section*{Data Availability}
To facilitate the reproduction of our work, all the code and selected collision case videos are available at \url{https://github.com/yagol2020/DiffScenario}.

\bibliographystyle{ACM-Reference-Format}
\bibliography{ref}

\end{document}